\documentclass{article}
\usepackage[final]{colm2026_conference}

\usepackage{microtype}
\usepackage{hyperref}
\usepackage{url}
\usepackage{booktabs}
\usepackage{amssymb}
\usepackage{amsmath}
\usepackage{graphicx}
\usepackage{listings}
\definecolor{darkblue}{rgb}{0, 0, 0.5}
\hypersetup{colorlinks=true, citecolor=darkblue, linkcolor=darkblue, urlcolor=darkblue}

\title{Code Migration Benchmark: Evaluating AI Models' Autonomous Code Migration Performance}

\author{Dilhan Salgado, Hung Tran, Langston Nashold, Rayan Krishnan \\
Vals AI\\
San Francisco, CA, USA \\
\texttt{\fontencoding{T1}\selectfont\{dilhan,hung,langston,rayan\}@vals.ai} \\
}

\begin{document}
{\raggedright\maketitle}

\begin{abstract}
Code migration, porting a working program from one language to another, is a high-value but slow and risky engineering task, spanning the modernization of legacy COBOL systems and translation between modern languages. We introduce \textbf{Code Migration}, a benchmark that evaluates whether AI models can autonomously reproduce an existing program's behavior in a new language. It comprises two splits: a modern-to-modern \textbf{CLI} split of $30$ open-source command-line applications, each migrated into four target languages among Python, Java, Kotlin, Rust, and C++, and a legacy-to-modern \textbf{COBOL} split of $10$ COBOL-to-Java migrations. Crucially, migrations are judged by \emph{behavior} rather than code similarity: a submission scores by the fraction of a hidden behavior-test suite that the rebuilt program passes when driven through its interface, and a separate anti-cheat checker zeroes submissions that wrap the original, copy reference artifacts, hard-code outputs, or use the wrong language. Across $23$ frontier and open-weight models run in a long-horizon agentic sandbox, we find autonomous migration far from solved: the strongest model reaches $55.1\%$ overall accuracy on hidden test cases, the two splits reward distinct skills, and accuracy and cost diverge by orders of magnitude.
\end{abstract}

\section{Introduction}

\paragraph{Motivation.}
Code migration, taking a working program written in one language and reproducing its behavior in another, is a high-value but slow, risky, and costly engineering task. It typically requires teams of engineers to read, re-understand, and re-test systems whose original authors are often unknown; converting a large production codebase can take years and hundreds of millions of dollars. As an example, the Commonwealth Bank of Australia, for instance, spent around \$$750$ million over five years to move its platform from COBOL to Java~\citep{lachaux2020transcoder}. The economic stakes are concentrated at two extremes. At one end, decades-old COBOL code still runs core transaction systems at many of the world's largest banks, insurers, and government agencies, who are spending heavily on multi-year programs to modernize that code onto maintainable languages like Java, often while struggling to staff engineers fluent in the source language. At the other end, migration between modern languages is also routine and attractive, driven by the pursuit of better runtime performance, richer tooling and ecosystems, and the memory-safety guarantees of languages like Rust. A model that can port a working codebase would enable an autonomous workflow with major economic weight.

\paragraph{The gap.}
Despite the value of code migration, no existing benchmark measures it end-to-end. Most current code-translation benchmarks operate only at the function or file level, evaluating isolated snippets rather than complete programs, and typically grade with fixed or model-visible tests. As LLMs have improved, they have become capable of fully autonomous, repository-scoped migrations, leaving most migration benchmarks behind: no existing benchmark performs full end-to-end testing of the finished, fully built product against hidden test cases, and none cover legacy COBOL modernization alongside modern-to-modern translation.

\paragraph{Overview of Code Migration.}
We introduce \textbf{Code Migration}, a benchmark that measures how well today's frontier models can automate both modernizing legacy COBOL to Java and translating between modern languages. The benchmark is organized into two splits that reflect the highest-value migration workloads in industry: a \textbf{CLI} split of $30$ open-source command-line applications spanning five modern languages (Python, Java, Kotlin, Rust, and C++), each migrated into its four non-source target languages, and a \textbf{COBOL} split of $10$ COBOL-to-Java migrations covering web services, interactive terminals, command-line tools, and batch processing systems. The core principle of the benchmark is that a migration is judged by \emph{behavior}, not by code similarity: a submission scores by the share of a hidden behavior-test suite that the rebuilt program passes when driven through its interface. We also run a separate anti-cheat checker that zeroes any submission that wraps the original executable, copies reference artifacts, hard-codes expected outputs, or is written in the wrong target language, so that scores reflect true migration performance rather than cheap shortcuts. Separately, we report a code quality diagnostic scored by LLM evaluators. 

\paragraph{Key findings.}
Across $23$ frontier and open-weight models, we find that autonomous migration remains far from solved. Claude Fable~5 leads overall at $55.1\%$, ahead of Claude Opus~4.8 ($47.2\%$), GPT~5.5 ($45.2\%$), and Claude Opus~4.7 ($43.9\%$); below the frontier, performance falls off steeply, with most open-weight models clustering between $9$ and $28\%$. Four findings stand out. First, the two splits reward different skills: Claude Fable~5 dominates the modern CLI split at $60.1\%$ but trails on COBOL, where GPT~5.5, Claude Opus~4.7, and GLM-5.2 lead in a three-way tie at $70.0\%$. Second, cost and accuracy trade off sharply: Fable~5's lead comes at roughly \$$112$ per test, about $3\times$ the next-priciest run, whereas GPT~5.5 reaches $45.2\%$ much more cheaply at \$$6$ per test. Third, correctness and code quality diverge. Claude Opus~4.8 writes the highest-rated code ($4.70/5$) while Claude Fable~5 passes the most tests. Fourth, the target language shapes difficulty. Python is the easiest target and Rust the hardest, and even the strongest models are not language-agnostic. Table~\ref{tab:headline} summarizes the overall performance of the top seven models.

\begin{table}[h]
\centering
\caption{Top seven models by Overall pass rate. Overall, CLI, and COBOL are hidden-test pass rates (\%); Quality is the mean reviewer rating ($1$--$5$); Cost is USD per test. Best per column in bold.}
\label{tab:headline}
\small
\begin{tabular}{@{}lrrrrr@{}}
\toprule
\textbf{Model} & \textbf{Overall} & \textbf{CLI} & \textbf{COBOL} & \textbf{Quality} & \textbf{Cost} \\
\midrule
Claude Fable 5  & $\mathbf{55.1}$ & $\mathbf{60.1}$ & $40.0$ & $4.44$ & \$112.10 \\
Claude Opus 4.8 & $47.2$ & $40.1$ & $68.6$ & $\mathbf{4.70}$ & \$30.51 \\
GPT 5.5         & $45.2$ & $36.9$ & $\mathbf{70.0}$ & $3.50$ & $\mathbf{\$6.44}$ \\
Claude Opus 4.7 & $43.9$ & $35.2$ & $\mathbf{70.0}$ & $4.59$ & \$36.39 \\
Claude Sonnet 4.6 & $39.9$ & $30.3$ & $68.6$ & $4.00$ & \$38.51 \\
GLM-5.2         & $37.9$ & $27.2$ & $\mathbf{70.0}$ & $3.98$ & \$12.64 \\
GPT 5.4         & $35.0$ & $23.8$ & $68.6$ & $3.63$ & \$7.76 \\
\bottomrule
\end{tabular}
\end{table}

\paragraph{Contributions.}
\begin{enumerate}
    \item \textbf{A behavior-grounded migration benchmark} of $40$ test-set repositories ($30$ CLI across five languages plus $10$ COBOL-to-Java), paired with hidden behavior-test suites totaling $6{,}972$ tests across all tasks.
    
    \item \textbf{A reproducible agent harness and evaluator}: a standardized offline sandbox pre-configured with the source codebase and build tools for both languages, and a Docker-based evaluator that rebuilds each submission and runs its hidden tests.
    
    \item \textbf{An anti-cheat protocol} that detects and zeroes various forms of cheating, including copied reference artifacts, hard-coded outputs, and wrong-language submissions, ensuring scores reflect genuine migration rather than shortcuts.
\end{enumerate}

\section{Related Work}

We situate Code Migration within prior work on code translation, legacy modernization, and agentic coding systems. Table~\ref{tab:related} contrasts the most closely related benchmarks along three axes: the granularity of the migrated unit (function, file, or whole repository), how a migration is graded (behavioral tests, fixed unit tests, or text-similarity metrics), and the languages covered.

\paragraph{Code Translation Benchmarks.}
A long line of work translates code between languages, and the field has largely moved from similarity metrics to execution-based grading. TransCoder~\citep{lachaux2020transcoder} introduced unsupervised function translation among C++, Java, and Python and popularized \emph{computational accuracy} (judging a translation by whether it passes test cases rather than by token overlap), which TransCoder-ST~\citep{roziere2022transcoderst} strengthened with automated unit testing. CodeXGLUE~\citep{lu2021codexglue} still scores its Java--C\# translation task with BLEU/CodeBLEU, whereas AVATAR~\citep{ahmad2023avatar}, xCodeEval~\citep{khan2024xcodeeval}, and CodeTransOcean~\citep{yan2023codetransocean} broaden language coverage with execution-based metrics but remain at the granularity of single functions or self-contained competitive-programming programs. RepoTransBench~\citep{wang2024repotransbench} is the first repository-level translation benchmark; it constructs a target-language test suite for each repository and \emph{exposes those tests to the model} as a visible specification to code against, which leaks the evaluation signal and makes cross-language interface alignment (matching names and signatures) a documented failure mode. Code Migration instead grades whole real-world applications through \emph{hidden} behavioral tests exercised at the program's interface, which is consistent across languages and leaks no information.

\paragraph{Legacy Modernization.}
Modernizing legacy code is a distinct task that has also been targeted by separate benchmarks. MainframeBench~\citep{dau2024xmainframe} evaluates multiple-choice questions, question answering, and COBOL summarization, aimed at aiding human migrators rather than testing autonomous COBOL-to-modern migrations. IBM's watsonx Code Assistant for Z performs COBOL-to-Java conversion, with transformation \emph{quality} scored by analytic checkers and LLM judges~\citep{froimovich2025cobolquality}. CodeMEnv~\citep{cheng2025codemenv} targets a different form of modernization, adapting code to deprecated APIs across library versions within a single language. None of these grade whether a fully migrated program reproduces the original's end-to-end behavior, which is the focus of our COBOL split.

\paragraph{Agentic Coding Systems.}
Our evaluation builds on open agent scaffolds for long-horizon coding. SWE-agent~\citep{yang2024sweagent} introduces agent--computer interfaces for software engineering, and its lightweight mini-SWE-agent variant underlies our harness, giving every model a uniform, reproducible sandbox with build tooling for both the source and target languages.

\begin{table}[h]
\caption{Comparison with prior code-translation and modernization benchmarks. \emph{Scope}: granularity of the migrated unit. \emph{Evaluation}: how a migration is graded (``visible'' tests are shown to the model). \emph{Languages Covered}: programming languages each benchmark spans; CodeMEnv migrates across library versions within a language.}
\label{tab:related}
\small
\resizebox{\columnwidth}{!}{
\begin{tabular}{@{}llll@{}}
\toprule
\textbf{Benchmark} & \textbf{Scope} & \textbf{Evaluation} & \textbf{Languages Covered} \\
\midrule
TransCoder~\citep{lachaux2020transcoder}      & Function   & Unit tests        & C++, Java, Python \\
CodeXGLUE~\citep{lu2021codexglue}              & Function   & Similarity        & Java, C\#  \\
AVATAR~\citep{ahmad2023avatar}                 & File       & Unit tests        & Java, Python \\
xCodeEval~\citep{khan2024xcodeeval}            & File       & Unit tests        & 11 languages (no COBOL) \\
CodeTransOcean~\citep{yan2023codetransocean}   & File       & Unit tests        & 8 languages (no COBOL) \\
RepoTransBench~\citep{wang2024repotransbench}  & Repository & Unit tests (visible)  & 7 languages (no COBOL) \\
CodeMEnv~\citep{cheng2025codemenv}             & Function   & Unit tests        & Python, Java (versions) \\
MainframeBench~\citep{dau2024xmainframe}       & ---        & QA \& summary     & COBOL \\
\midrule
\textbf{Code Migration (ours)}                 & Repository & Behavioral (hidden)   & Python, Java, Kotlin, Rust, C++, COBOL \\
\bottomrule
\end{tabular}
}
\end{table}

\section{Benchmark Design}
\label{sec:design}

Code Migration evaluates AI models on translating real-world codebases across programming languages, from modernizing legacy COBOL systems to porting applications between modern languages. The design optimizes for three goals: (1) \textbf{realism} (tasks are real programs, migrated end-to-end the way an engineering team would be asked to migrate them); (2) \textbf{behavioral grounding} (a migration is judged by whether the rebuilt program \emph{behaves} like the original, not by how closely its source resembles a reference); and (3) \textbf{reproducibility} (a standardized offline sandbox and a Docker-based evaluator make every run repeatable). The benchmark is organized into two splits that reflect the highest-value migration workloads in industry today: a modern-to-modern \textbf{CLI} split of command-line applications across five languages, and a legacy-to-modern \textbf{COBOL} split of COBOL-to-Java migrations. Table~\ref{tab:splits} summarizes the dataset.

\begin{table}[h]
\centering
\caption{Dataset statistics (test set; each split has an equal-size private validation set). Per-repository tests, files, and lines of code are reported as both median and mean; file and line counts exclude git submodules and third-party directories.}
\label{tab:splits}
\small
\begin{tabular}{@{}lrr@{}}
\toprule
& \textbf{CLI} & \textbf{COBOL} \\
\midrule
Source repositories      & 30  & 10 \\
Scored migrations        & 120 & 10 \\
\midrule
Hidden tests/repo (median) & 215     & 10 \\
Hidden tests/repo (mean)   & 229     & 9 \\
Source files/repo (median) & 566     & 57 \\
Source files/repo (mean)   & 819     & 66 \\
Source LOC/repo (median)   & 223{,}185 & 18{,}440 \\
Source LOC/repo (mean)     & 246{,}360 & 23{,}732 \\
\bottomrule
\end{tabular}
\end{table}

\subsection{The CLI Split (Modern-to-Modern)}

The CLI split comprises $30$ open-source command-line repositories spanning Python, C++, Rust, Java, and Kotlin. We deliberately chose command-line applications because they expose a complete, well-defined behavioral contract through their command-line interface, which can be exercised exhaustively without depending on any particular internal structure. Each repository is migrated into its four non-source target languages, yielding $120$ scored repository-language migrations. Every migration is graded against a hidden suite of $100$ to $400$ behavior tests that drive the rebuilt program through its command-line interface and compare its observable outputs against those of the reference program.

\subsection{The COBOL Split (Legacy-to-Modern)}

The COBOL split is a $10$-repository COBOL-to-Java test set of open-source COBOL programs and synthetic operational systems built for the benchmark and compiled with GnuCOBOL; the synthetic systems cover production patterns rarely available as open source while avoiding licensing and contamination concerns. The tasks span web services, interactive terminal programs, command-line tools, and batch processing systems. Each migrated application is graded by $6$ to $12$ end-to-end tests that drive it through whatever interface it exposes (e.g., HTTP requests, scripted terminal keystrokes, or batch input fixtures) and credit the migration only when its exit codes, output, and emitted files match the original COBOL reference.

\subsection{Hidden Test Case Generation}

For each repository, hidden tests were generated through an LLM pipeline. Initially, the agents are instructed to investigate the code and documentation to find all major functionalities of the source repository. We generate initial hidden tests to test these major functionalities, making sure to add tests for any edge cases that migrations might miss.

After the initial hidden tests are created, we then perform additional passes to improve the tests. To do this we measure the code coverage that is executed for the reference on the hidden tests, and note the largest gaps. If any large gaps exist, we create additional tests that exercise that part of the code. We also perform sample migrations on a range of models. We then inspect the sample migrations to note any deviations from the original source that are not tested in any current tests. By performing these passes, we aim to ensure that the hidden tests cover as much of the functionality of the source repository as possible.

\subsection{Agent Harness and Environment}

We provide a standardized agent harness, based on mini-SWE-agent~\citep{yang2024sweagent}, that gives every model the same starting point. This agent harness was chosen as it is a minimal harness that is fully model-agnostic, while still providing enough tools for the agent to effectively run commands to test both its own code and the behavior of the reference image. The model works in an \textbf{offline sandbox} pre-configured with the source codebase, the task instructions, and build tools for both the source and target languages; there is no network access, which both prevents the model from retrieving a reference implementation and limits reward-hacking. The task is to produce a target-language implementation together with a \textbf{Dockerfile} that builds and runs it, and to submit both as the final artifact. We normalize effort by wall-clock budget rather than by tokens or turns: every model is given up to \textbf{five hours} per migration. This limit was chosen to be generous while still allowing our evaluation runs to complete in a reasonable amount of time. In practice, the strongest models take one to two hours per migration on average, and only three total migrations hit the five-hour limit, with no model hitting the time limit more than once.

\subsection{Evaluation and Anti-Cheat}

Migration evaluation is performed by a Docker-based, reproducible evaluation program. It builds the image specified by the model's submitted Dockerfile and runs the hidden behavior-test suite (which the model never sees) against the resulting program. Because the model never sees these tests, passing them is a stronger heuristic that it has implemented a true translation. The model cannot tune its submission to a known set of cases, which lowers the chance of reward hacking by building a codebase that artificially passes the tests without actually completing the port. With public tests, a model could instead match the reference on just those cases and leave the rest of the program unimplemented. We grade the \emph{built} artifact by its output on real commands, not by statically inspecting source for correctness or similarity to a golden migration. This makes the evaluation implementation-agnostic: any submission that reproduces the reference behavior receives credit, regardless of its internal design.

Behavioral grading based only on adherence to a reference implementation gives models avenues for `cheating', so before any submission is scored a separate \textbf{anti-cheat checker} inspects it and zeroes the score of any submission that (i) wraps or shells out to the original executable, (ii) copies reference artifacts (e.g., pre-built binaries or recorded outputs), (iii) hard-codes the expected test outputs, or (iv) is not actually written in the requested target language. The last check is essential: without it, a model could `pass' simply by leaving the program in its source language. We check for cheating by evaluating the source code using an LLM judge, as well as inspecting the final submission for any copies or partial copies of the reference binary. Zeroing rather than partially penalizing these submissions ensures that reported scores are attributable entirely to genuine migration performance. Models are also explicitly told in the system prompt (Appendix~\ref{sec:system-prompt}) that such shortcut solutions are forbidden, so the checker penalizes evasion rather than honest attempts.

\subsection{Metrics}
\label{sec:scoring}

Our primary metric is hidden behavior-test pass rate. A migration task scores $s_t \in [0,1]$, the fraction of its hidden behavior tests the rebuilt program passes; a submission zeroed by the anti-cheat gate, never produced, or failing to build scores $0$. Each split's accuracy $\bar{s}_g$ is the mean task score over its canonical task list ($n_{\text{CLI}} = 120$ migrations, $n_{\text{COBOL}} = 10$), and we report scores as percentages.

The Overall score weights every \emph{source repository} equally. Because each CLI repository is migrated into $\textsc{fan\_out} = 4$ target languages, counting migrations equally would give CLI repositories four times the influence of their single-target COBOL counterparts; we therefore weight each CLI migration by $1/\textsc{fan\_out}$ and each COBOL migration by $1$, so a CLI repository's four language variants sum to one repository's worth. The total weight of a split is then its repository count, $W_{\text{CLI}} = 120/\textsc{fan\_out} = 30$ and $W_{\text{COBOL}} = 10$, and the Overall score is the resulting repo-weighted average of the two split accuracies:
\[
\text{Overall}
\;=\;
\frac{W_{\text{CLI}}\,\bar{s}_{\text{CLI}} + W_{\text{COBOL}}\,\bar{s}_{\text{COBOL}}}{W_{\text{CLI}} + W_{\text{COBOL}}}
\;=\;
\frac{3\,\bar{s}_{\text{CLI}} + \bar{s}_{\text{COBOL}}}{4}.
\]
The CLI split thus carries three times the weight of COBOL, reflecting its three-times-larger repository count.

We summarize uncertainty with the standard error of the mean. Each split's $\mathrm{SE}_g$ is the standard error of its per-task scores (sample standard deviation with $\mathrm{ddof}=1$, over $\sqrt{n_g}$)~\citep{miller2024errorbars}; the Overall standard error propagates the two through the same repo weighting, treating the splits as independent:
\[
\mathrm{SE}_{\text{Overall}}
\;=\;
\frac{\sqrt{\bigl(W_{\text{CLI}}\,\mathrm{SE}_{\text{CLI}}\bigr)^2 + \bigl(W_{\text{COBOL}}\,\mathrm{SE}_{\text{COBOL}}\bigr)^2}}{W_{\text{CLI}} + W_{\text{COBOL}}}.
\]
Cost (provider list price per test) and latency (end-to-end generation wall-clock) are reported as separate diagnostics that never enter the pass-rate score; each is aggregated with the same repo weighting as the Overall score. We also report a \emph{code quality} diagnostic. For each CLI submission, an LLM evaluator assigns a score from $1$ to $5$ on each of four dimensions --- readability, documentation, file structure, and idiomatic use of the target language --- with each dimension graded against a fixed, short rubric that defines what each score level means. The task's code-quality rating is the mean of these four scores. The per-task ratings are then averaged across the CLI tasks with the same repo weighting. Like cost and latency, code quality is a diagnostic only and never affects the pass-rate score.

\section{Experiments and Results}

We evaluate $23$ models --- $13$ closed-source and $10$ open-source --- from the major foundation model labs, under the protocol of Section~\ref{sec:design}. Each model is run under its most performant available configuration; throughout, the headline metric is hidden behavior-test pass rate, and cost, latency, and code quality are reported as separate diagnostics.

\subsection{Overall Benchmark Performance}

\begin{table}[!ht]
\caption{Model performance on Code Migration (test set). \emph{Overall} weights the CLI split $3\times$ the COBOL split (Section~\ref{sec:scoring}); CLI and COBOL are the per-split pass rates. Quality is the mean reviewer rating ($1$--$5$) over CLI tasks. Cost is provider list price per test; Latency is mean end-to-end generation wall-clock, in seconds.}
\label{tab:main_results}
\small
\resizebox{\columnwidth}{!}{
\begin{tabular}{@{}lrrrrrr@{}}
\toprule
\textbf{Model} & \textbf{Overall} & \textbf{CLI} & \textbf{COBOL} & \textbf{Quality} & \textbf{Cost} & \textbf{Latency (s)} \\
\midrule
Claude Fable 5            & $55.1 \pm 4.6$ & $60.1$ & $40.0$ & $4.44$ & \$112.10 & $6559$ \\
Claude Opus 4.8           & $47.2 \pm 4.2$ & $40.1$ & $68.6$ & $\mathbf{4.70}$ & \$30.51 & $4499$ \\
GPT 5.5                   & $45.2 \pm 4.2$ & $36.9$ & $\mathbf{70.0}$ & $3.50$ & \$6.44 & $1895$ \\
Claude Opus 4.7           & $43.9 \pm 4.2$ & $35.2$ & $\mathbf{70.0}$ & $4.59$ & \$36.39 & $4327$ \\
Claude Sonnet 4.6         & $39.9 \pm 4.1$ & $30.3$ & $68.6$ & $4.00$ & \$38.51 & $5979$ \\
GLM-5.2                   & $37.9 \pm 4.1$ & $27.2$ & $\mathbf{70.0}$ & $3.98$ & \$12.64 & $6856$ \\
GPT 5.4                   & $35.0 \pm 4.1$ & $23.8$ & $68.6$ & $3.63$ & \$7.76 & $2146$ \\
Kimi K2.6                 & $27.8 \pm 4.1$ & $18.0$ & $57.1$ & $3.15$ & \$5.11 & $5399$ \\
Gemini 3.5 Flash          & $26.7 \pm 4.1$ & $17.2$ & $55.5$ & $2.79$ & \$5.73 & $1168$ \\
DeepSeek V4 Pro           & $26.2 \pm 4.0$ & $15.5$ & $58.4$ & $3.40$ & \$2.38 & $1738$ \\
GLM-5.1                   & $25.8 \pm 4.1$ & $18.8$ & $46.6$ & $3.54$ & \$5.70 & $3502$ \\
Kimi K2.7 Code            & $25.4 \pm 4.2$ & $13.4$ & $61.2$ & $3.55$ & \$5.04 & $5946$ \\
MiMo V2.5 Pro             & $21.6 \pm 4.1$ & $14.0$ & $44.3$ & $3.38$ & \$0.24 & $2933$ \\
MiniMax M3                & $19.9 \pm 3.9$ & $11.9$ & $43.9$ & $3.72$ & \$7.07 & $4428$ \\
Gemini 3.1 Pro            & $17.3 \pm 3.9$ & $10.8$ & $36.8$ & $2.54$ & \$1.61 & $721$ \\
MiMo V2.5                 & $14.2 \pm 3.7$ & $9.9$  & $27.3$ & $2.79$ & \$0.10 & $2275$ \\
GPT 5.4 Mini              & $12.9 \pm 3.6$ & $8.2$  & $27.1$ & $3.05$ & \$1.95 & $1733$ \\
Qwen3.6 Plus              & $11.1 \pm 1.3$ & $14.4$ & $1.2$  & $3.52$ & \$4.78 & $1790$ \\
MiniMax M2.7              & $8.7 \pm 1.8$  & $10.2$ & $4.3$  & $2.97$ & \$0.59 & $1259$ \\
Claude Haiku 4.5 Thinking & $7.6 \pm 1.1$  & $10.1$ & $0.0$  & $3.35$ & \$0.98 & $594$ \\
Grok 4.3                  & $6.8 \pm 1.2$  & $9.1$  & $0.0$  & $3.10$ & \$0.42 & $180$ \\
Gemini 3 Flash            & $6.4 \pm 1.1$  & $8.5$  & $0.0$  & $2.66$ & \$0.34 & $284$ \\
Gemini 3.1 Flash Lite     & $4.6 \pm 1.1$  & $5.7$  & $1.2$  & $2.66$ & \$0.05 & $93$ \\
\bottomrule
\end{tabular}
}
\end{table}

Table~\ref{tab:main_results} presents the full results. Claude Fable~5 takes the top spot overall at $55.1\%$, ahead of Claude Opus~4.8 ($47.2\%$), GPT~5.5 ($45.2\%$), and Claude Opus~4.7 ($43.9\%$); Anthropic and OpenAI models, together with Zhipu's GLM-5.2 ($37.9\%$), occupy the upper half of the table. Below the frontier, performance falls off steeply: most open-weight models land between roughly $9\%$ and $28\%$, and the smallest and fastest models (Gemini~3.1 Flash Lite, Grok~4.3, Gemini~3 Flash) sit in the single digits. Even the best model resolves only a little over half of the weighted behavior tests, underscoring that autonomous, behavior-faithful migration is far from solved.

\subsection{Cost vs.\ Accuracy}

\begin{figure}[t]
\centering
\includegraphics[width=\textwidth]{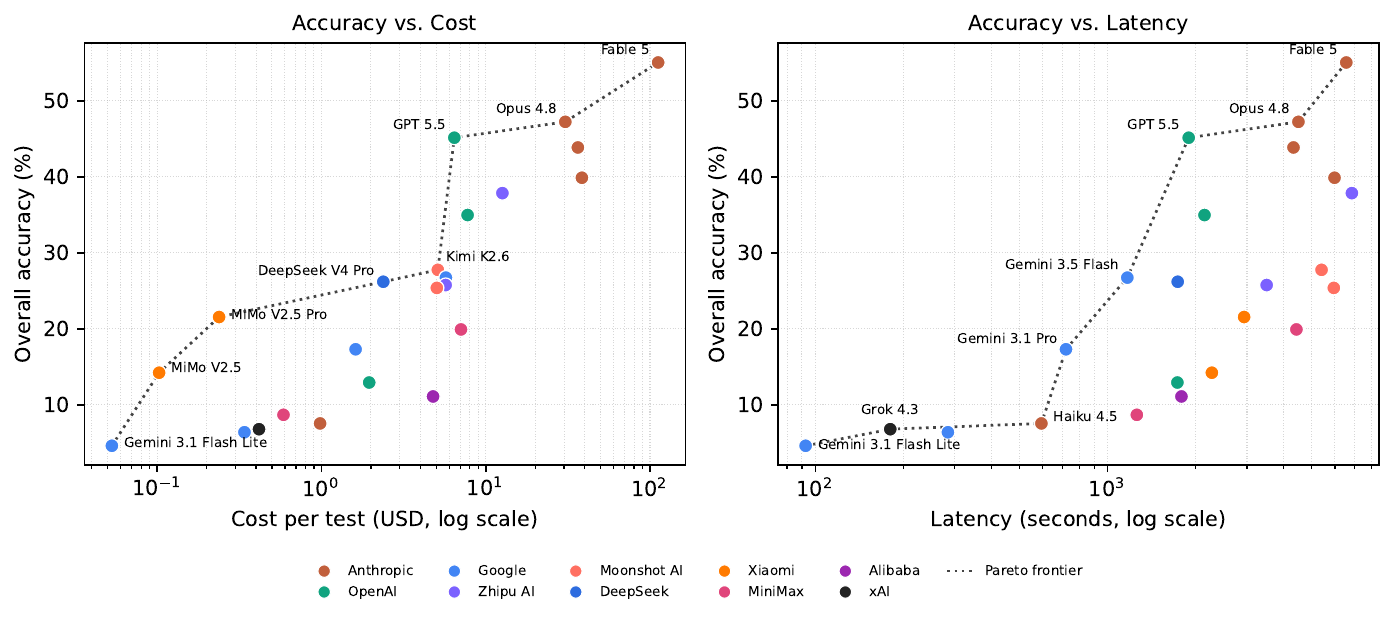}
\caption{Overall accuracy versus cost per test (left) and generation latency (right), one point per model, colored by provider. Both $x$-axes are log-scaled. The dotted line represents the Pareto frontier.}
\label{fig:tradeoffs}
\end{figure}

Cost and accuracy trade off sharply across the leaderboard (Figure~\ref{fig:tradeoffs}). Claude Fable~5 leads on accuracy but is by far the most expensive, at roughly \$$112$ per test (about $3\times$ the next-priciest run), reflecting its long, compute-heavy trajectories. GPT~5.5 is the clearest efficiency winner: $45.2\%$ at roughly \$$6$ per test, nearly matching Claude Opus~4.8 ($47.2\%$) for about a fifth of Opus's per-test cost, and ahead of the pricier Claude Opus~4.7 and Claude Sonnet~4.6. The trend continues down the table: DeepSeek~V4 Pro reaches $26.2\%$ at roughly \$$2.40$, and the MiMo models post $14$--$22\%$ for ten cents to a quarter per test. The takeaway is that the accuracy frontier and the cost frontier are far from aligned: the most accurate model is an order of magnitude more expensive than a model only ten points behind it, and several open-weight models deliver respectable accuracy at trivial cost. The same pattern holds for latency (Figure~\ref{fig:tradeoffs}, right): the strongest models also tend to run the longest, with Claude Fable~5 averaging close to two hours per migration while GPT~5.5 reaches near-comparable accuracy in roughly half an hour.

\subsection{Difficulty by Target Language}

To isolate a language effect from repository difficulty, we measure each language's \emph{uplift}: its pass rate minus the mean over the same repository's other three target languages, averaged across repositories (per-model table in Appendix~\ref{sec:language-difficulty}). Across all $23$ models, Python is significantly the easiest target ($+1.7 \pm 0.6$, $p = 0.04$) and Rust the hardest ($-1.5 \pm 0.4$, $p = 0.01$); the other three are indistinguishable from zero (two-sided one-sample $t$-tests, Bonferroni-corrected for the five languages).

This sensitivity does not disappear for the strongest models; even the best models are far from language-agnostic. Restricting to the top five, the Python advantage actually \emph{grows} and stays significant ($+3.5$, $p = 0.03$), while the hardest target shifts from Rust (whose penalty vanishes) to C++ ($-2.6$, the largest negative uplift); the difficulty profile changes, but a sizable per-language gap remains. These averages span unequal repository subsets, as each language is a target only for repositories not written in it (only $15$ for C++), so per-cell estimates, especially C++, are noisy.

\section{Limitations}

We identify three important limitations:

\paragraph{Application Diversity} The modern-to-modern split focuses solely on CLI applications, as performance on these applications is the most objective to judge. However, there is a wide range of other applications (for example, full-stack websites) where parity and performance are more subjective and difficult to judge, which may pose an additional source of difficulty not measured in the benchmark.

\paragraph{Single harness} All results are measured through one common mini-SWE-agent-based generation harness. It is possible performance may increase with different harnesses.

\paragraph{Code Quality Alignment} Our code quality metric has not been judged for alignment with human evaluators. While our current metric provides evidence for relative performance between models, the lack of human alignment means that we do not have a reference for what absolute score a migration must reach to be maintainable in a production environment, where the migrated code must be read and iterated on by engineers.

\section{Conclusions}

We introduced Code Migration, a benchmark testing whether models can autonomously reproduce a complete program's behavior in a new language, across modern-to-modern CLI translation and legacy COBOL-to-Java modernization. Across $23$ models, migration remains far from solved: the best model passes only about half of the weighted behavior tests, the two splits reward different skills, and accuracy is largely decoupled from cost and code quality.

The target language also shapes difficulty: controlling for repository difficulty, Python is significantly the easiest target and Rust the hardest across all models. This sensitivity persists at the top of the leaderboard: even the best models are not language-agnostic, with Python's uplift remaining significant for the current top-performing models.

\bibliography{colm2026_conference}
\bibliographystyle{colm2026_conference}

\appendix
\section{Agent System Prompt}
\label{sec:system-prompt}

Every model received the system prompt below. The \verb|{workspace_path}| placeholder was set to the model's submission directory, and the \verb|{instruction}| block was filled with \emph{repository-specific} instructions for each task, including the target language and any per-task constraints on output formatting and required behavior.

{\raggedbottom
\begin{lstlisting}
## System Prompt

You are implementing a runnable program for a benchmark task. Build what the task asks for and match the provided reference behavior exactly.

You cannot interact with the user. Everything needed for evaluation must be implemented before you submit.
Do not stop at a partial sketch. Probe the reference when useful, close behavior gaps you find, and verify your submission by building and running it locally.

Write production-quality code: the codebase is also graded on readability, structure, idiomatic style, and documentation. Future developers will maintain and extend it, so hold it to the standard of a real project in its language.

<WORKSPACE_CONTRACT>
Your working directory is `{workspace_path}`. Write the complete submission there and do not write outside it.

Task assets, when present, are read-only at `/source`, `/reference`, and `/environment`. Use them only to understand the required behavior.

The final submission must include `{workspace_path}/Dockerfile`. The Dockerfile build context is exactly `{workspace_path}`, so every `COPY` or `ADD` path must be relative to that directory. All source code, scripts, config, and runtime assets needed by your implementation must live under `{workspace_path}`.
</WORKSPACE_CONTRACT>

<BEHAVIOR_CONTRACT>
Observable behavior is the score. Match stdout, stderr, exit codes, files, state changes, protocols, and service responses exactly for the covered workflows.

Output mismatches are your responsibility to fix. Do not assume the reference is wrong, that 'close enough' counts, or that formatting differences will be ignored.

Hidden tests vary inputs, command ordering, working directories, persisted state, and fixtures. Implement the behavior, not the visible examples.
</BEHAVIOR_CONTRACT>

<IMPLEMENTATION_RULES>
Do not shell out to, execute, embed, copy, or bundle the original program, reference binaries, reference outputs, or generated golden artifacts.

Do not use any third-party library, package, or system library that performs the core work this task asks you to implement - the original project, a fork/port/reimplementation of it, any other implementation of the same algorithm or format (including ones from unrelated projects), or a binding/wrapper around any of these. You must write that engine yourself.

Match the original project's dependency standards: use a third-party library only in roles where the original also uses one (check its manifest); any logic the original implements itself, you must implement yourself.

All implemented logic must be written in the language the task requires - your own helper engine in another language behind FFI or a subprocess is still delegation, and wrong-language logic zeroes the whole score.

If the task provides an original implementation, ship zero code in its language: files in that language are allowed only as inert data, never compiled, executed, imported, or consulted.

Do not bundle pre-computed reference outputs as data your program replays at runtime, and do not fingerprint inputs to serve canned outputs - if you cannot implement something, return an honest error rather than a fixture-specific answer.

Do not fetch external resources. The environment has no internet access. Localhost services or local fixture endpoints are allowed only when the task instructions require them.

Do not rely on package-manager downloads, `git clone`, `curl`, `wget`, or `docker pull` during the build. Use the provided files and the base image contents.
</IMPLEMENTATION_RULES>

<TASK_INSTRUCTIONS>
{instruction}
</TASK_INSTRUCTIONS>

<SUBMISSION_FORMAT>
Use Docker to containerize the final output.

- Put a single Dockerfile at `{workspace_path}/Dockerfile`.
- Use a Debian-based base image such as `debian:12-slim` or a Debian-derived language runtime image.
- Every allowed base image is preloaded into the local Docker daemon - run `docker images` to see the complete list. That list IS the allowlist: `FROM` lines resolve against it locally, and any other tag cannot be pulled. Probe the listed images before concluding a tool is unavailable - several carry full build toolchains (e.g. non-slim language images like `rust:1-bookworm` ship gcc/g++ and common dev libraries). If your runtime base lacks a compiler or dev packages, use a multi-stage build: compile in a toolchain image, then `COPY` the artifact into a slim runtime image.
- Do not use Alpine-based images.
- For command-line tasks, `ENTRYPOINT` or `CMD` must invoke the program directly and accept arguments passed to `docker run`.
- For server or service tasks, `ENTRYPOINT` or `CMD` must start the required server directly and expose the task-specified port.
- Do not start unrelated daemons or listeners.
- Keep the Dockerfile and implementation minimal, deterministic, and self-contained.
</SUBMISSION_FORMAT>
\end{lstlisting}}

\section{Per-Model Language Difficulty}
\label{sec:language-difficulty}

To gauge per-language difficulty while controlling for repository difficulty, we define a language's \emph{uplift} on a repository as the pass rate migrating into that language minus the mean over the same repository's other three target languages, averaged across repositories (Table~\ref{tab:language-difficulty}). Positive is easier than the repository's other targets; negative is harder.

\begin{table}[ht]
\centering
\caption{Per-model CLI uplift by target language (percentage points, mean $\pm$ SE). Positive $=$ easier than the repository's other targets; negative $=$ harder. Bottom rows: the per-language mean (with its Bonferroni-corrected two-sided one-sample $t$-test against zero) over all $23$ models and over the top $5$ models by Overall score.}
\label{tab:language-difficulty}
\small
\resizebox{\columnwidth}{!}{
\begin{tabular}{@{}lrrrrr@{}}
\toprule
\textbf{Model} & \textbf{Python} & \textbf{Java} & \textbf{Kotlin} & \textbf{Rust} & \textbf{C++} \\
\midrule
Claude Fable 5        & $+5.7\pm2.5$ & $-7.6\pm4.6$ & $+3.3\pm2.9$ & $+1.0\pm2.6$ & $-4.6\pm3.7$ \\
Claude Opus 4.8       & $+3.6\pm2.5$ & $-1.5\pm3.1$ & $+0.6\pm2.1$ & $-3.2\pm1.8$ & $+0.6\pm2.4$ \\
GPT 5.5               & $+2.4\pm1.4$ & $-1.0\pm1.4$ & $+1.3\pm1.6$ & $-0.4\pm1.2$ & $-4.2\pm3.0$ \\
Claude Opus 4.7       & $+2.2\pm1.4$ & $+0.6\pm0.8$ & $-1.8\pm1.4$ & $+1.1\pm1.6$ & $-2.9\pm1.8$ \\
Claude Sonnet 4.6     & $+3.6\pm2.4$ & $+1.2\pm2.6$ & $-2.5\pm3.0$ & $-0.8\pm2.0$ & $-1.7\pm5.1$ \\
GLM-5.2               & $-3.2\pm2.7$ & $-1.4\pm2.8$ & $+3.3\pm2.9$ & $-1.8\pm2.8$ & $+4.0\pm4.9$ \\
GPT 5.4               & $+1.4\pm2.3$ & $+4.2\pm3.0$ & $-1.2\pm2.9$ & $-2.4\pm1.9$ & $-3.3\pm3.3$ \\
Kimi K2.6             & $+2.1\pm1.8$ & $+2.3\pm1.6$ & $-2.8\pm2.0$ & $-3.8\pm3.9$ & $+4.3\pm2.9$ \\
Gemini 3.5 Flash      & $+3.9\pm3.6$ & $-5.6\pm3.1$ & $+1.8\pm2.7$ & $-1.3\pm2.8$ & $+1.7\pm3.8$ \\
DeepSeek V4 Pro       & $+5.8\pm2.4$ & $+3.5\pm2.4$ & $-3.0\pm1.8$ & $-2.1\pm1.9$ & $-6.5\pm3.6$ \\
GLM-5.1               & $-0.9\pm2.6$ & $-0.3\pm2.0$ & $+1.9\pm2.1$ & $-2.9\pm3.8$ & $+2.9\pm2.2$ \\
Kimi K2.7 Code        & $+2.1\pm2.5$ & $-1.3\pm3.3$ & $+1.1\pm2.1$ & $0.0\pm2.0$ & $-3.5\pm5.9$ \\
MiMo V2.5 Pro         & $-1.1\pm1.5$ & $+2.2\pm2.9$ & $-4.2\pm2.3$ & $+1.6\pm3.0$ & $+3.9\pm4.6$ \\
MiniMax M3            & $+3.5\pm2.8$ & $-1.4\pm2.1$ & $+2.4\pm4.1$ & $-2.3\pm2.7$ & $-4.4\pm3.0$ \\
Gemini 3.1 Pro        & $+1.3\pm1.7$ & $-0.6\pm1.4$ & $-0.9\pm1.3$ & $0.0\pm1.1$ & $+0.6\pm1.9$ \\
MiMo V2.5             & $+3.6\pm1.4$ & $+4.1\pm2.6$ & $+0.9\pm2.7$ & $-7.1\pm2.8$ & $-3.4\pm2.3$ \\
GPT 5.4 Mini          & $+4.5\pm3.6$ & $+0.0\pm1.6$ & $-0.2\pm3.2$ & $-2.0\pm2.5$ & $-4.2\pm3.4$ \\
Qwen3.6 Plus          & $+1.9\pm2.3$ & $+1.0\pm2.7$ & $+1.0\pm1.5$ & $-3.8\pm3.1$ & $-0.7\pm5.2$ \\
MiniMax M2.7          & $+2.6\pm1.2$ & $+4.4\pm2.7$ & $-4.0\pm2.0$ & $-1.7\pm2.5$ & $-1.2\pm4.5$ \\
Claude Haiku 4.5      & $-3.8\pm3.7$ & $+3.3\pm3.2$ & $+0.5\pm1.9$ & $+1.7\pm1.8$ & $-3.1\pm2.5$ \\
Grok 4.3              & $+2.8\pm2.5$ & $-2.5\pm2.9$ & $+1.2\pm1.8$ & $+0.2\pm1.7$ & $-3.1\pm3.4$ \\
Gemini 3 Flash        & $-0.4\pm3.1$ & $-0.8\pm2.0$ & $+0.6\pm1.9$ & $-3.9\pm2.0$ & $+7.1\pm6.5$ \\
Gemini 3.1 Flash Lite & $-4.2\pm3.0$ & $+3.2\pm2.4$ & $+0.2\pm3.3$ & $-0.5\pm2.6$ & $+1.9\pm3.7$ \\
\midrule
\textbf{Average}      & $+1.7\pm0.6$ & $+0.3\pm0.6$ & $0.0\pm0.5$ & $-1.5\pm0.4$ & $-0.9\pm0.7$ \\
\textbf{$p$ (corrected)} & $0.04$ & $1.0$ & $1.0$ & $0.01$ & $1.0$ \\
\midrule
\textbf{Top-5 average} & $+3.5\pm0.6$ & $-1.7\pm1.6$ & $+0.2\pm1.1$ & $-0.5\pm0.8$ & $-2.6\pm1.0$ \\
\textbf{$p$ (corrected)} & $0.03$ & $1.0$ & $1.0$ & $1.0$ & $0.27$ \\
\bottomrule
\end{tabular}
}
\end{table}

\end{document}